\pdfoutput=1
\documentclass[runningheads]{llncs}
\usepackage{float}
\usepackage[table]{xcolor}
\usepackage{graphicx}
\usepackage[T1]{fontenc}
\usepackage{lmodern}
\usepackage{amsmath}
\usepackage{amssymb}
\usepackage{booktabs} 
\usepackage{makecell} 
\usepackage{tabularx}
\usepackage{placeins}
\usepackage{tikz}

\newcolumntype{L}{>{\raggedright\arraybackslash}X}
\newcolumntype{Y}{>{\centering\arraybackslash}X}

\definecolor{ForestGreen}{rgb}{0.13,0.55,0.13}
\definecolor{red}{rgb}{1,0,0}
\definecolor{linkcolor}{rgb}{0.21,0.49,0.74}
\definecolor{TableGray}{HTML}{F2F2F2}
\definecolor{FlexBlue}{HTML}{0072B2}
\definecolor{FlexOrange}{HTML}{E69F00}
\newcommand{\scoregain}[2]{\mbox{\textbf{#1}\hspace{0.12em}{\scriptsize$\uparrow$#2}}}
\newcommand{\shadedmidrule}{\specialrule{\lightrulewidth}{0pt}{\belowrulesep}}
\newcommand{\shadedbottomrule}{\specialrule{\heavyrulewidth}{0pt}{\belowrulesep}}
\newlength{\figonepanelheight}
\newlength{\figoneimageheight}
\usepackage[pagebackref,breaklinks,colorlinks,allcolors=linkcolor]{hyperref}

\begin{document}
\title{PCMF: Turning Visual Context into Persistent Evidence with Surprise-Adaptive Memory}
\titlerunning{PCMF for Grounded Generation}
\author{%
Xianhui~Lu\inst{1,\ast,\dagger}\orcidID{0009-0008-5925-2866}
\and
Guangyi~Deng\inst{2,\ast}\orcidID{0009-0007-4290-7443}
\and
Jinghao~Wei\inst{3,\ast}\orcidID{0009-0009-7742-6118}
\and
Jichang~Li\inst{1, 4, \dagger}\orcidID{0000-0001-5778-2232}%
}
\authorrunning{X. Lu et al.}

\institute{Sun Yat-sen University, Guangzhou, China
\and
Shanghai Jiao Tong University, Shanghai, China
\and
Xi'an Jiaotong-Liverpool University, Suzhou, China
\and
Pengcheng Laboratory, Shenzhen, China
\\
{\tt\small luxh53@mail2.sysu.edu.cn, alan.d@sjtu.edu.cn,\\  jinghao.wei24@student.xjtlu.edu.cn, lijch237@mail.sysu.edu.cn}
}

\maketitle
\begin{NoHyper}
    \renewcommand{\thefootnote}{\ensuremath{\ast}}
    \footnotetext{These authors contributed equally to this work.}

    \renewcommand{\thefootnote}{\ensuremath{\dagger}}
    \footnotetext{Corresponding authors: Xianhui Lu and Jichang Li.}
\end{NoHyper}
\begin{abstract}
Modern vision encoders produce increasingly long streams of visual tokens, but making more evidence available does not ensure that an autoregressive decoder will continue to use it. We introduce the Persistent Contextual Memory Framework (\textbf{PCMF}), a surprise-adaptive visual context memory that couples learned persistent priors with input-specific neural memory updated by associative gradient surprise. PCMF either replaces a controlled caption decoder or refines the visual prefix of a frozen vision--language model through a zero-start residual path. Across four controlled visual interfaces, PCMF raises CIDEr by 9.13--11.05 points. On frozen Qwen2.5-VL-3B, it improves all eight caption metrics at 4K visual tokens, while the observed CIDEr margin expands from 1.08 at 1K to 2.85 at 4K. Correct-image, target-position, and distractor interventions, together with VSTAR, SigLIP~2, and BLIP-2 results, show that the benefit extends across evidence-use diagnostics, hosts, and datasets.

\end{abstract}

\section{Introduction}
\label{sec:intro}

An image captioner sees the entire image before writing its first word. Yet a detail that is obvious at the outset---a bat in a player's hands, a zebra beside a person, or a slice of cake on a plate---can vanish from the description as generation unfolds. This tension becomes sharper as modern vision encoders expose finer image detail through increasingly long sequences of patch tokens~\cite{dosovitskiy2020image,bai2025qwen25vl}: the additional tokens make more evidence available, but also leave the decoder with more visual content to organize while its textual history grows. The central challenge is therefore no longer only how much visual context a model can receive, but how much of that context remains usable when each new word is predicted.

\begin{figure}[t!]
    \centering
    \begin{minipage}[t]{0.65\textwidth}
        \vspace{0pt}
        \centering
        \begin{minipage}[c][\figonepanelheight][c]{\linewidth}
            \centering
            \begin{tikzpicture}
                \node[inner sep=0,anchor=south west] (teaser) at (0,0)
                    {\includegraphics[height=\figoneimageheight,trim=0 40bp 0 0,clip]{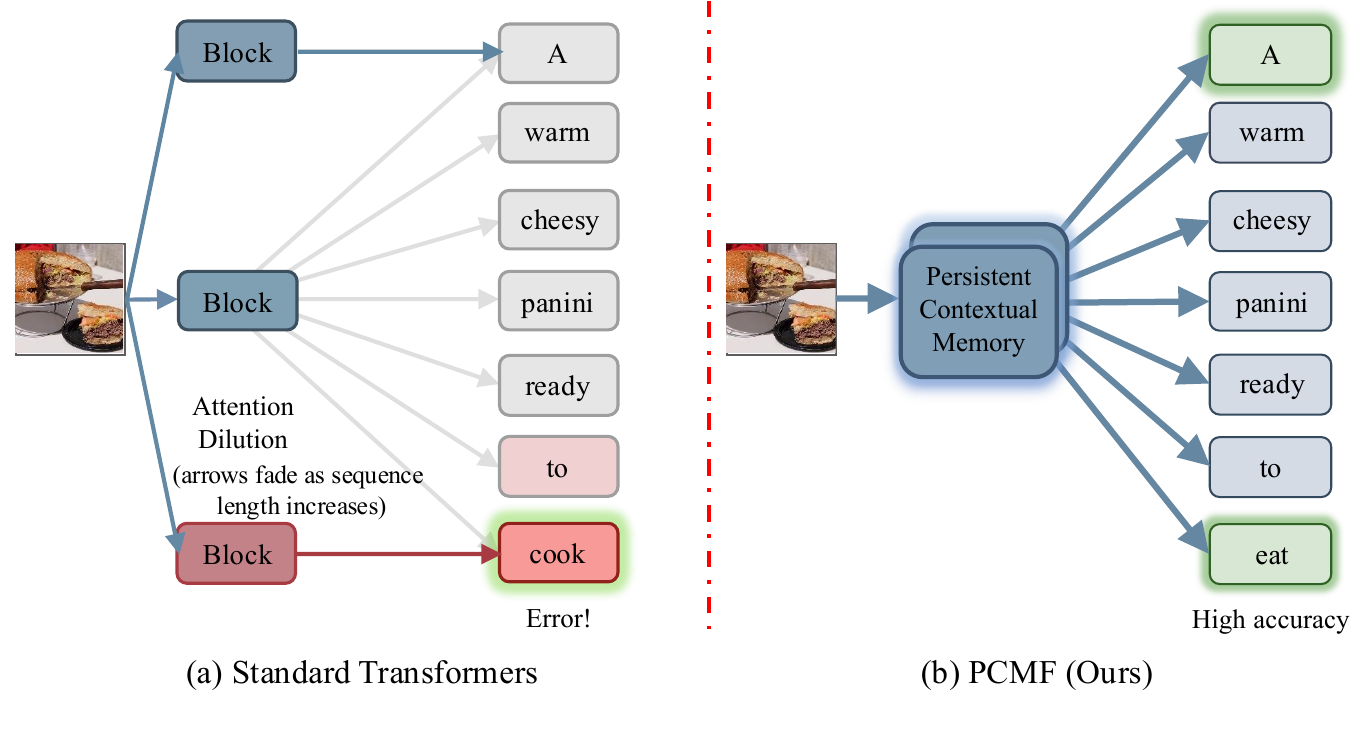}};
                \begin{scope}[x={(teaser.south east)},y={(teaser.north west)}]
                    \fill[white] (0.462,0.248) rectangle (0.511,0.922);
                    \node[anchor=east,font=\bfseries\fontsize{5.6}{6.0}\selectfont,text=FlexOrange]
                        at (0.385,1.035) {Context fades};
                    \draw[->,>=stealth,line width=0.38pt,draw=black!55]
                        (0.405,1.035) -- (0.635,1.035);
                    \node[anchor=west,font=\bfseries\fontsize{5.6}{6.0}\selectfont,text=FlexBlue]
                        at (0.655,1.035) {Memory persists};
                \end{scope}
            \end{tikzpicture}
        \end{minipage}
        \par\vspace{0.12em}
        \noindent
        \makebox[0.5\linewidth][c]{\footnotesize\textbf{(a)} Standard Transformer}%
        \makebox[0.5\linewidth][c]{\footnotesize\textbf{(b)} PCMF (Ours)}
    \end{minipage}
    \hfill
    \begin{minipage}[t]{0.32\textwidth}
        \vspace{0pt}
        \centering
        \begin{minipage}[c][\figonepanelheight][c]{\linewidth}
            \centering
            \includegraphics[height=\figoneimageheight]{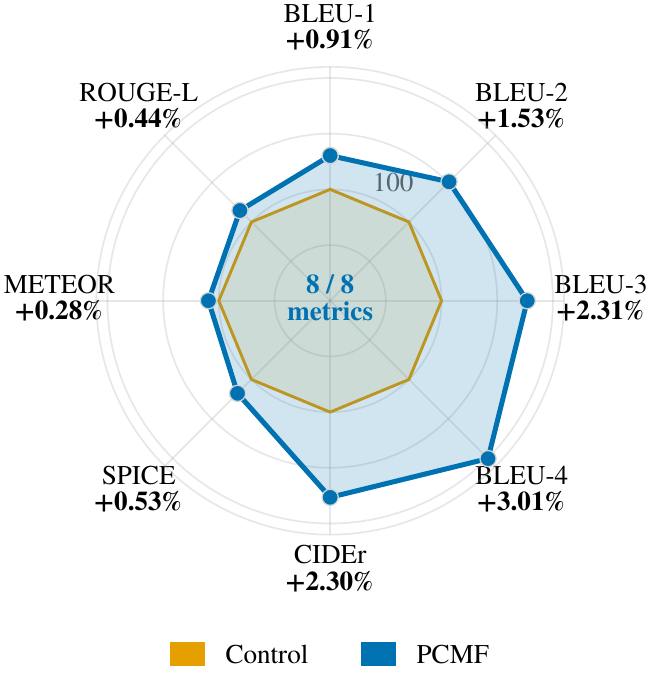}
        \end{minipage}
        \par\vspace{0.12em}
        {\footnotesize\textbf{(c)} Metric-wide gains}
    \end{minipage}
    \caption{From transient visual context to persistent evidence. (a) Standard decoding allows decisive visual cues to fade as text accumulates. (b) PCMF writes image-conditioned evidence into persistent memory and returns it to later generation. (c) Relative to the vanilla frozen Qwen host (100 ring), PCMF improves every reported caption metric at 4K.}
    \label{fig:teaser}
\end{figure}

More visual context, however, is not automatically more usable visual evidence. Long-context and multimodal studies show that information may be encoded yet under-used when it occupies unfavorable positions or competes with accumulated context~\cite{liu2023lost,tian2025position,shu2025videoxl,yu2026vismem}. In an autoregressive captioner, visual tokens enter early and subsequently compete with an expanding language prefix. Attention can then spread across visual and textual states, weakening the route from a decisive image detail to a later word---a behavior we call \textit{attention dilution} (Figure~\ref{fig:teaser}(a)). The practical consequence is familiar: captions omit small objects, substitute generic categories, or fall back on plausible language priors. This leads to a natural question: \textit{can a model turn a transient visual-token stream into persistent evidence that generation can continue to use?}

Memory offers a way to move from passive context accumulation to input-dependent organization. Titans treats attention and memory as complementary associative systems and updates a neural memory according to gradient-based surprise~\cite{behrouz2024titans}. In PCMF, surprise has a precise operational meaning: when the current memory poorly explains a token's key--value association, the gradient of the associative-memory objective induces a stronger update. This provides a natural organizing signal for dense visual streams, allowing the memory state to respond most strongly to associations it does not already explain. Recent extensions of neural and latent memory to visual modeling further support this direction~\cite{park2025videotitans,yu2026vismem}. Captioning nevertheless poses a distinct requirement: memory must sit at the visual--language boundary, carry reusable task priors, and form a contextual state for the current image.

We therefore introduce the \textbf{Persistent Contextual Memory Framework (PCMF)}, a surprise-adaptive visual context memory for grounded generation. PCMF combines three complementary routes: data-independent persistent memory provides stable task-level priors; input-specific neural memory is written and retrieved within the current visual sequence; and a memory-conditioned path returns the resulting evidence to language generation. The same principle supports two interfaces. A \textbf{Persistent Contextual Decoder (PCD)} replaces transient causal decoding in controlled captioning models, while a zero-start residual memory path augments the visual prefix of frozen pretrained hosts (Figure~\ref{fig:teaser}(b)). In its frozen-host form, PCMF changes how visual evidence is carried into generation without requiring the host to relearn its visual or language backbone.

Our experiments ask not only whether PCMF improves captioning, but whether it makes visual context more usable. Across four controlled visual interfaces, PCMF raises CIDEr by 9.13--11.05 points. On frozen Qwen2.5-VL-3B~\cite{bai2025qwen25vl}, it improves all eight caption metrics at 4K visual tokens (Figure~\ref{fig:teaser}(c)), while the observed CIDEr margin expands from 1.08 at 1K to 2.85 at 4K. Correct-image, target-position, and far-distractor interventions further show that the gain is accompanied by stronger use and retention of relevant visual evidence. The improvements extend to fine-grained VSTAR evaluation~\cite{wu2023vstar}, frozen BLIP-2~\cite{li2023blip2}, and shared SigLIP~2 features~\cite{tschannen2025siglip2} across COCO, Flickr8K, and NoCaps.

In summary, our contributions are threefold:
\begin{itemize}
    \item We identify \textbf{visual context utilization under visual scaling} as a central bottleneck for grounded generation: richer visual-token streams are valuable only when their evidence remains available to autoregressive decoding.
    \item We introduce PCMF, which couples persistent task priors with input-specific neural memory updated by surprise, then reinjects the resulting representation through either a controlled decoder or a frozen-host residual interface.
    \item We establish the effectiveness of this design through controlled comparisons, modern frozen hosts, 1K--4K visual-token scaling, evidence interventions, fine-grained evaluation, and cross-dataset transfer.
\end{itemize}

\section{Related Work}
\label{sec:related_work}

\paragraph{Visual context in captioning.}
Image captioning has progressed from global CNN features~\cite{he2016deep} and region grounding~\cite{anderson2018bottom} to patch encoders~\cite{dosovitskiy2020image} and vision--language pretraining~\cite{radford2021learning,li2022blip,sharma2018conceptual}. Modern VLMs now expose dense image evidence as long visual-token streams~\cite{bai2025qwen25vl,shu2025videoxl}, while recent captioners pursue more complete descriptions and harder forms of grounding~\cite{tang2026cccaption,li2026groundingme}. Yet more tokens do not guarantee better use: visual representations can be redundant, weakly integrated, diffusely routed, or displaced by language priors~\cite{chen2024fastv,fan2026visualtokens,long2026languageprior,liu2026adaptiveflow,luo2025thinkingdrifts}. Together with known context- and position-sensitivity~\cite{liu2023lost,tian2025position}, this shifts the question from how much visual context is supplied to how reliably it remains usable.

\paragraph{Visual and sequence memory.}
Sequence models have long reduced extended histories through sparse attention~\cite{zhou2021informer} or retrieved feature stores~\cite{wu2019long}. More recent VLMs scale visual positions~\cite{ge2025v2pe} and preserve evidence through learnable, compressed-KV, or feedback-driven memory~\cite{diko2025rewind,chen2026flexmem,yamao2026qvic}; related neural and latent memories have also emerged in video prediction and VLMs~\cite{park2025videotitans,yu2026vismem}. These methods make memory increasingly effective at managing long multimodal context. PCMF addresses the complementary image-captioning problem: it places memory at the visual--language boundary and repeatedly returns organized visual evidence to generation.

\paragraph{Associative memory at test time.}
Titans~\cite{behrouz2024titans} casts memory as a learnable associative model whose parameters are updated by the gradient of a key--value reconstruction objective. This formulation provides more than storage: reconstruction surprise determines what deserves a stronger write. PCMF brings that principle to visual context, coupling persistent task priors with an input-specific memory and retrieving the resulting evidence through either a controlled caption decoder or a frozen-VLM interface.

\section{Methodology}
\label{sec:Methodology}

\begin{figure}[t]
    \centering
    \includegraphics[width=0.95\textwidth]{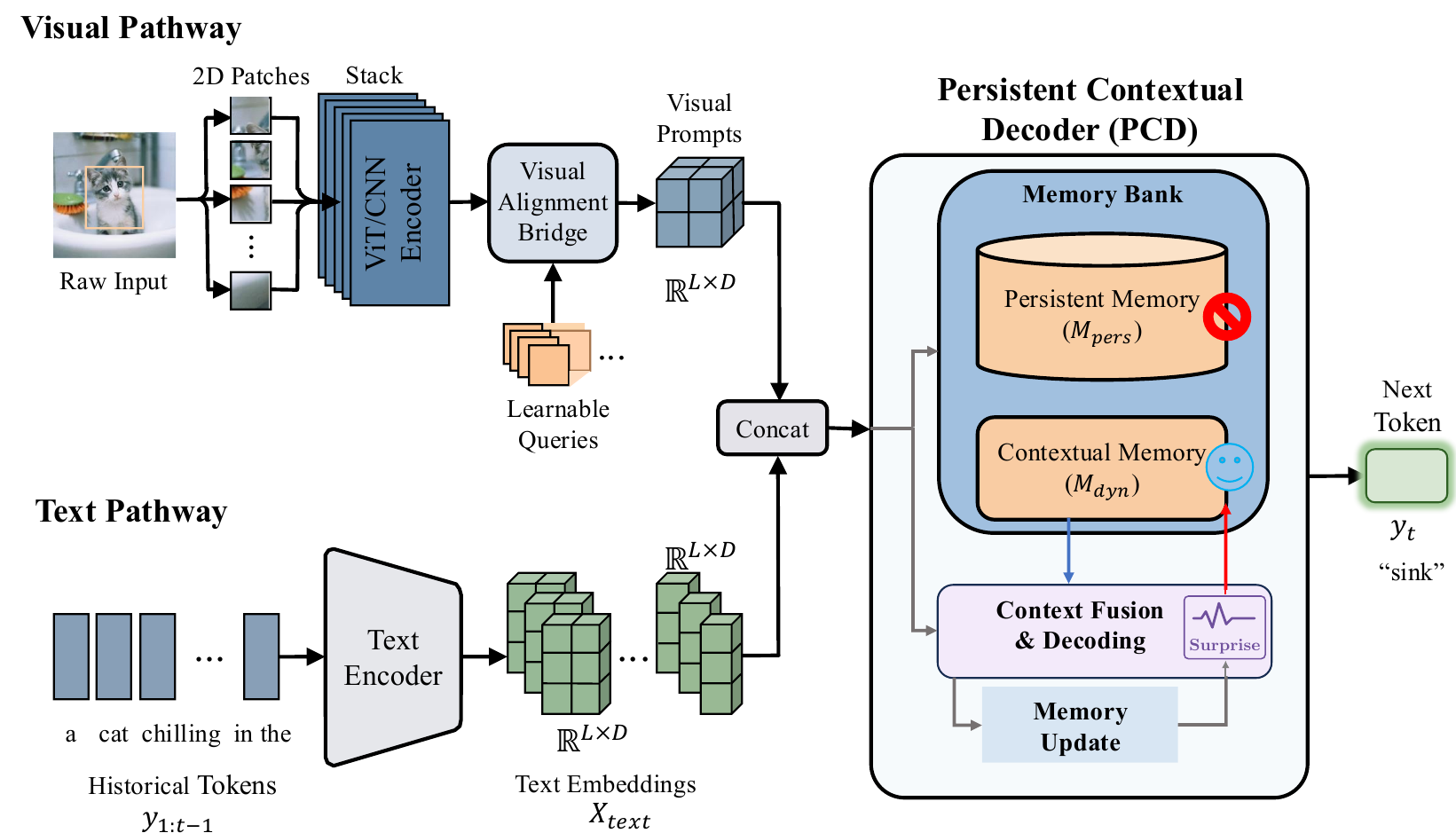}
    \caption{Overview of PCMF. A visual encoder and learned projection produce ordered visual prompts, which are concatenated with text embeddings and passed to the Persistent Contextual Decoder (PCD). Within PCD, persistent priors and input-specific neural memory support writing, retrieval, and memory-conditioned caption generation.}
    \label{fig:structure}
\end{figure}

PCMF is designed around one requirement: visual evidence that enters early should remain accessible throughout autoregressive generation. Figure~\ref{fig:structure} gives the complete data flow. A visual encoder first produces an ordered token sequence; persistent priors and an input-specific associative state then organize that sequence; finally, retrieval returns the resulting evidence to either a controlled decoder or a frozen host. We next formalize these stages.

\subsection{Visual Context Sequence}
For an image $I$, a visual encoder $\mathcal{E}_{\mathrm{vis}}$ produces $N$ tokens $V\in\mathbb{R}^{N\times d_v}$. The controlled model preserves this token sequence and maps it to the decoder width with a learned linear projection, positional embedding $P_v$, and visual-modality embedding $e_v$:
\begin{equation}
V=\mathcal{E}_{\mathrm{vis}}(I),\qquad Z=VW_v+P_v+e_v.
\end{equation}
The positional embedding is interpolated when the visual-token count changes. With text embeddings $T=\mathcal{E}_{\mathrm{tok}}(y_{<t})+e_t$, the decoder receives $X=[Z;T]$ and minimizes
\begin{equation}
\mathcal{L}_{\mathrm{cap}}=-\sum_{t=1}^{T}\log p_{\Theta}(y_t\mid y_{<t},Z).
\end{equation}
Preserving the full sequence is deliberate. Unlike a single pooled image vector, $Z$ retains the order and multiplicity of the evidence exposed by the encoder, allowing memory to operate over individual associations instead of compressing the image into one fixed summary before decoding begins.

\subsection{Surprise-Adaptive Context Memory}
How should evidence persist without treating every token identically? PCMF partitions $X$ into segments $C_1,\ldots,C_M$ of length $S$ and maintains two forms of memory. Persistent key--value vectors remain visible to every segmented-attention layer, while long-term tokens connect adjacent segments; together, they encode reusable task priors. In parallel, a neural memory $M_{\phi}$ carries the associative state of the current input.

The distinction is functional. Persistent vectors capture regularities shared across the training distribution, whereas $M_{\phi}$ records associations formed by the current visual--text sequence. Every segment therefore receives stable priors without collapsing image-specific evidence into a static prompt.

For projected keys and values $(k_i,v_i)$ in segment $C_m$, memory writing minimizes the reconstruction objective
\begin{equation}
\mathcal{L}^{(m)}_{\mathrm{mem}}(\phi)=\sum_{i\in C_m}\eta_i\,
\mathrm{MSE}\!\left(M_{\phi}(k_i),v_i\right).
\end{equation}
Its negative gradient is the associative \emph{surprise}: poorly reconstructed associations induce stronger updates. PCMF combines this signal with an input-dependent step size, momentum, and forgetting,
\begin{equation}
g_m=-\nabla_{\phi_{m-1}}\mathcal{L}^{(m)}_{\mathrm{mem}},\qquad
u_m=\beta_m u_{m-1}+g_m,\qquad
\phi_m=(1-\lambda_m)\phi_{m-1}+u_m,
\end{equation}
where $\eta_i$ is predicted per token, while $\beta_m$ and $\lambda_m$ are predicted from the current segment. Queries retrieve $M_{\phi_m}(q_i)$ into the residual stream before segmented causal attention. The causal mask exposes persistent priors and preceding tokens but not future tokens. This state evolves within one input and is reset between inputs; it does not update the host model weights.

Only the within-input memory state changes; the host weights do not. Reconstruction error determines what receives a stronger write, momentum integrates related evidence across neighboring segments, and forgetting releases stale state. Retrieval then returns the resulting representation to the residual stream used for token prediction.

\subsection{Controlled and Frozen-Host Interfaces}
The same memory principle is exposed through two interfaces. In the \textbf{Persistent Contextual Decoder (PCD)}, it replaces the causal decoder and predicts caption tokens from the joint visual--text sequence. For a frozen vision--language model, PCMF instead refines only the visual prefix through a zero-start residual path:
\begin{equation}
\widetilde V=V+W_{\mathrm{up}}\,G_{\mathrm{PCMF}}
\bigl(W_{\mathrm{down}}\operatorname{LN}(V)\bigr),
\qquad W_{\mathrm{up}}=0\ \text{at initialization}.
\end{equation}
At initialization, the interface therefore reproduces the released host exactly; training learns only how visual evidence is presented to its frozen language stack. Qwen2.5-VL uses this prefix path directly. In BLIP-2, the global PCMF signal gates a local patch-grid residual before the Q-Former while preserving the class token. The SigLIP~2 study instead shares one frozen visual stream between the controlled causal and PCD decoders.

The two interfaces answer different questions. Controlled decoding isolates memory-conditioned generation; the frozen-host path tests whether memory can refine visual evidence without relearning a pretrained visual or language backbone.

\subsection{Optimization}
\label{optimization}
Controlled models first train the projection and PCD with the visual encoder frozen; where encoder refinement is used, the visual encoder is subsequently optimized at a smaller learning rate. This first aligns memory to a stable visual space and then permits limited task adaptation. In pretrained-host experiments, the host remains frozen and only the PCMF interface is optimized, keeping the comparison focused on the added memory path.

\section{Experiments}
\label{sec:experiments}

\subsection{Experimental Settings}

\noindent\textbf{Datasets and metrics.}
We use COCO 2014~\cite{Lin2014ECCV} with the Karpathy split~\cite{Karpathy2015CVPR}, and evaluate transfer on Flickr8K and NoCaps. We report BLEU-n~\cite{papineni2002bleu}, METEOR~\cite{banerjee2005meteor}, ROUGE-L~\cite{lin2004rouge}, CIDEr~\cite{vedantam2015cider}, and SPICE~\cite{anderson2016spice}, using CIDEr as the primary metric.

\noindent\textbf{Training and inference.}
Within each controlled comparison, both arms share image preprocessing, tokenization, optimization, and decoding settings; only the decoder interface changes. Encoder schedules follow Sec.~\ref{optimization}. In pretrained-host experiments, the released host remains frozen. Taken together, the evaluation separates three questions that are often conflated: whether memory changes decoding under controlled training, whether the same principle transfers through a frozen pretrained host, and whether the gain persists as visual context scales or shifts across datasets.

\subsection{Controlled Memory Decoding}
\label{sec:decoder_analysis}

\begin{figure}[t]
    \centering
    \includegraphics[width=0.85\linewidth]{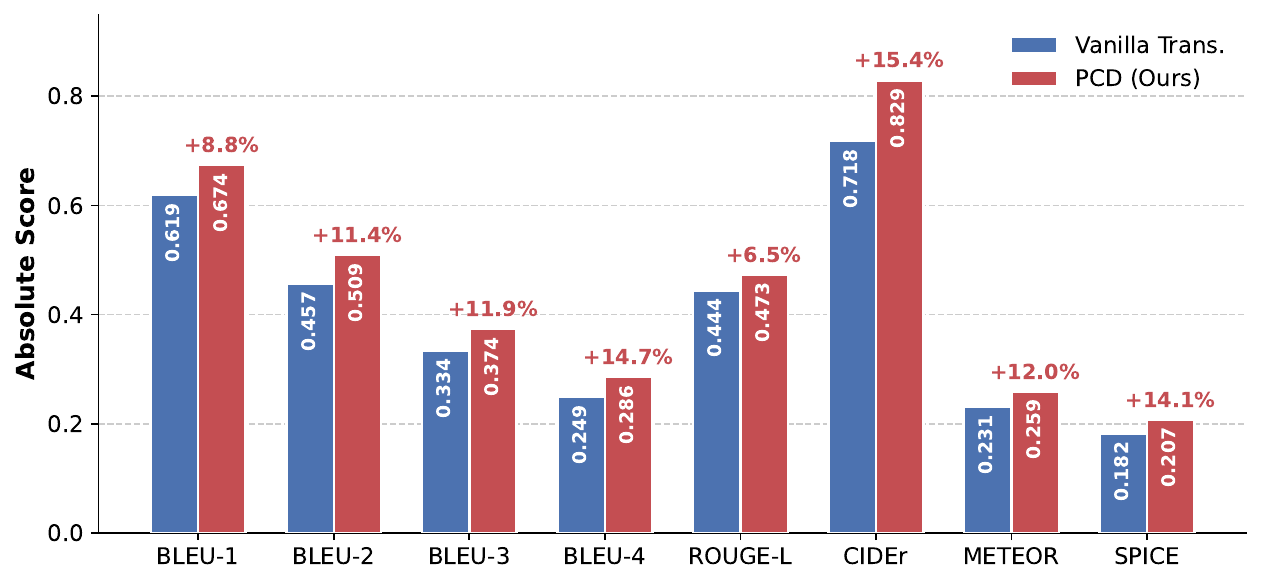}
    \caption{Controlled ViT-B/16 comparison. PCD improves all eight caption metrics over causal decoding.}
    \label{fig:ablation_bar}
\end{figure}

Memory-conditioned decoding improves every controlled visual interface. PCD raises all eight ViT-B/16 caption metrics (Figure~\ref{fig:ablation_bar}) and delivers 9.13--11.05 CIDEr gains across the four settings in Table~\ref{tab:controlled_breadth}(a). With the ViT frozen, CIDEr rises from 67.49 to 77.16, isolating the decoder gain from encoder adaptation.

The pattern survives both tuned and frozen encoders. Within each controlled comparison, the two arms share the visual stream, decoder scale, and optimization recipe; the common factor is therefore not a larger backbone or more favorable training, but the way PCD carries visual evidence forward as the caption unfolds. This distinguishes representational capacity from evidence availability: PCMF changes how encoded visual information reaches later tokens rather than enlarging the visual backbone itself.

\subsection{Transfer to a Frozen Modern Vision--Language Model}
The gain transfers to a frozen modern VLM through an interface containing less than 1\% of the host parameters. On COCO, PCMF improves all eight Qwen2.5-VL-3B~\cite{bai2025qwen25vl} metrics at both 2K and 4K visual tokens (Table~\ref{tab:qwen_transfer}); at 4K, CIDEr rises from 124.36 to 127.21. With the language stack frozen, the result shows that persistent context can strengthen a pretrained generator through its visual interface alone.

\begin{table}[ht]
    \caption{Frozen Qwen2.5-VL-3B on COCO. PCMF improves all eight metrics at both token budgets, with the larger CIDEr margin under 4K context.}
    \label{tab:qwen_transfer}
    \label{tab:qwen_transfer_2k_full}
    \centering
    \scriptsize
    \renewcommand{\arraystretch}{1.00}
    \setlength{\tabcolsep}{1.6pt}
    \begin{tabularx}{0.99\textwidth}{>{\centering\arraybackslash}p{0.07\textwidth}>{\raggedright\arraybackslash}p{0.17\textwidth}*{8}{Y}}
        \toprule
        Tokens & Visual adapter & B-1 & B-2 & B-3 & B-4 & M & R-L & C & S\\
        \midrule
        4K & Transformer & 78.73 & 61.84 & 46.66 & 34.53 & 29.15 & 57.39 & 124.36 & 22.88\\
        \rowcolor{TableGray} & + PCMF (Ours) & \textbf{79.45} & \textbf{62.79} & \textbf{47.73} & \textbf{35.57} & \textbf{29.23} & \textbf{57.64} & \textbf{127.21} & \textbf{23.00}\\
        & (vs. adapter) & (+0.72) & (+0.95) & (+1.08) & (+1.04) & (+0.08) & (+0.25) & (+2.85) & (+0.12)\\
        \midrule
        2K & Transformer & 78.71 & 61.99 & 46.88 & 34.81 & 29.47 & 57.55 & 126.71 & 23.26\\
        \rowcolor{TableGray} & + PCMF (Ours) & \textbf{79.71} & \textbf{63.14} & \textbf{48.07} & \textbf{35.88} & \textbf{29.48} & \textbf{57.88} & \textbf{128.68} & \textbf{23.38}\\
        \shadedbottomrule
    \end{tabularx}
\end{table}

The 2K setting shows the same metric-wide pattern, with CIDEr increasing from 126.71 to 128.68. PCMF thus helps before the longest tested stream, while its largest observed margin appears at the upper end of the evaluated range.

\begin{figure}[ht]
    \centering
    \includegraphics[width=\textwidth]{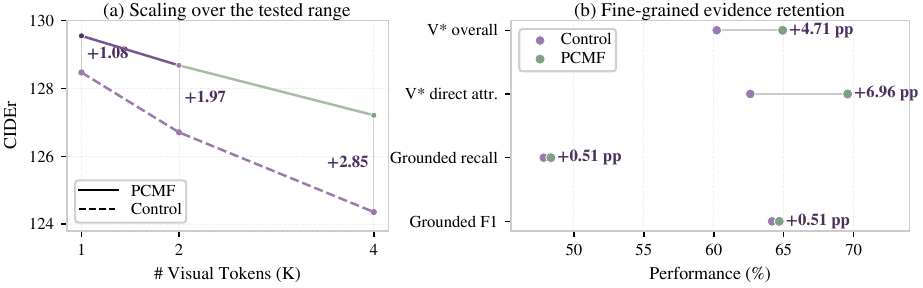}
    \caption{Evidence use in frozen Qwen2.5-VL-3B. (a) The observed CIDEr margin widens across the tested 1K--4K range. (b) PCMF improves VSTAR accuracy and near-parameter-matched grounded-object coverage.}
    \label{fig:qwen_scaling}
\end{figure}

As visual context grows from 1K to 4K tokens, the observed CIDEr margin widens from +1.08 to +2.85 (Figure~\ref{fig:qwen_scaling}). Fine-grained evidence follows the same direction: VSTAR~\cite{wu2023vstar} accuracy rises by +4.71 points overall and +6.96 points on direct attributes, while a near-parameter-matched PCMF variant improves grounded-object recall and F1 by approximately +0.51 points on COCO.

These diagnostics probe more than caption consensus. VSTAR stresses fine-grained attributes, whereas grounded-object recall asks whether visible entities survive into the generated description; improvements on both connect visual-token scaling to better evidence use.

\FloatBarrier
\subsection{Mechanism Analysis}
\begin{figure}[ht]
    \centering
    \includegraphics[width=\textwidth]{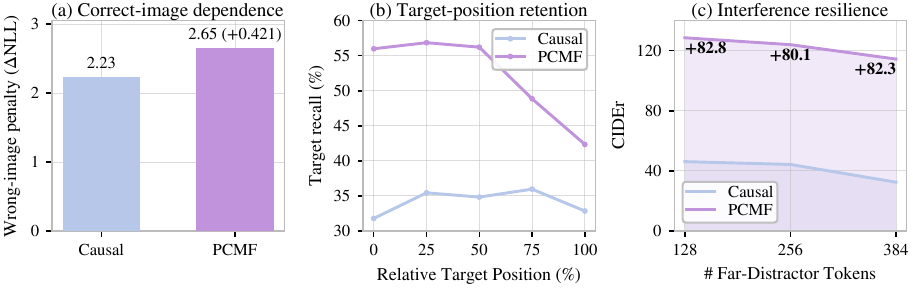}
    \caption{Interventions on visual evidence. (a) Sensitivity to replacing the correct image. (b) Target-category recall as the target moves behind increasing distractor context. (c) CIDEr under progressively longer far-distractor prefixes.}
    \label{fig:mechanism_dashboard}
\end{figure}

Aggregate caption scores do not reveal whether a decoder actually uses, retains, and protects the supplied image evidence. Three interventions test these behaviors directly (Figure~\ref{fig:mechanism_dashboard}). Replacing the correct image produces a larger NLL penalty under PCMF (2.65 versus 2.23; difference +0.421), indicating stronger image dependence. PCMF also retains substantially more target categories across five positions and preserves CIDEr under 128--384 far-distractor tokens, outperforming the causal decoder by +80.1 to +82.8. These deliberately adversarial gaps measure retained performance under interference, rather than ordinary COCO gains.

Each intervention isolates a different consequence of persistent evidence: wrong-image replacement tests use, target-position stress tests retention as competing context accumulates, and far-distractor prefixes test robustness under sustained interference. Taken together, their agreement across likelihood sensitivity, category retention, and stressed caption quality ties the aggregate gains to persistent evidence rather than surface-level language matching.

The advantage persists when longer context comes from genuine image resolution rather than constructed distractors. At 496 pixels, unchanged checkpoints receive 961 image patches---a length not seen during training. PCMF improves all eight caption metrics, raising CIDEr from 64.33 to 113.95 (+49.62); grounded-object recall and F1 increase by 9.19 and 9.61 points, respectively (Table~\ref{tab:highres_full}). The large separation is therefore a length-extrapolation effect: causal decoding degrades sharply beyond its training range, whereas PCMF remains usable under the 961-patch stress.

\begin{table}[ht]
    \caption{Length extrapolation to 496 pixels / 961 genuine patches using unchanged checkpoints beyond their training range. The causal decoder degrades sharply, whereas PCMF retains usable caption quality.}
    \label{tab:highres_full}
    \centering
    \scriptsize
    \renewcommand{\arraystretch}{1.00}
    \setlength{\tabcolsep}{3.2pt}
    \begin{tabularx}{\textwidth}{>{\raggedright\arraybackslash}p{0.18\textwidth}*{8}{Y}}
        \toprule
        Decoder & B-1 & B-2 & B-3 & B-4 & M & R-L & C & S\\
        \midrule
        Causal & 43.30 & 34.41 & 25.27 & 17.50 & 18.72 & 42.59 & 64.33 & 13.88\\
        \rowcolor{TableGray}PCMF (Ours) & \textbf{75.60} & \textbf{60.33} & \textbf{46.25} & \textbf{34.52} & \textbf{27.18} & \textbf{56.16} & \textbf{113.95} & \textbf{21.33}\\
        \shadedbottomrule
    \end{tabularx}
\end{table}

The high-resolution robustness is not confined to one aggregate score. PCMF recovers more grounded objects, and its CIDEr advantage remains large in every reference-length and annotated-object-complexity stratum (Table~\ref{tab:highres_diagnostics}). At a fixed checkpoint, disabling long-term memory reduces stressed CIDEr by 7.93 points and target-category recall by 3.68 points, further isolating the contribution of persistent context beyond neural retrieval.

\begin{table}[ht]
    \caption{Evidence within the same 961-patch stress test: grounded-object coverage and CIDEr grouped by reference length or annotated COCO categories. The gains persist across every group rather than one favorable caption length or scene complexity.}
    \label{tab:highres_diagnostics}
    \centering
    \scriptsize
    \renewcommand{\arraystretch}{1.00}
    \textbf{(a) Grounded-object coverage}

    \setlength{\tabcolsep}{12pt}
    \begin{tabularx}{\textwidth}{LYY}
        \toprule
        Decoder & Recall (\%) & F1 (\%)\\
        \midrule
        Causal & 32.57 & 48.74\\
        \rowcolor{TableGray}PCMF (Ours) & \textbf{41.76} & \textbf{58.35}\\
        \shadedbottomrule
    \end{tabularx}

    \vspace{0.45em}
    \textbf{(b) Output-independent strata}

    \setlength{\tabcolsep}{5.5pt}
    \begin{tabularx}{\textwidth}{>{\raggedright\arraybackslash}p{0.26\textwidth}>{\raggedright\arraybackslash}p{0.17\textwidth}*{2}{Y}}
        \toprule
        Slice criterion & Range & Causal & PCMF ($\Delta$)\\
        \midrule
        Reference length (tokens) & 7.8--9.6 & 72.91 & \scoregain{119.56}{46.65}\\
        & 9.6--10.2 & 70.33 & \scoregain{118.04}{47.71}\\
        & 10.2--11.0 & 62.67 & \scoregain{117.25}{54.59}\\
        & 11.0--19.6 & 55.00 & \scoregain{103.42}{48.42}\\
        \midrule
        Annotated categories & 0--1 & 68.70 & \scoregain{115.74}{47.04}\\
        & 2--3 & 64.73 & \scoregain{115.34}{50.61}\\
        & 4--13 & 60.04 & \scoregain{109.90}{49.86}\\
        \bottomrule
    \end{tabularx}
\end{table}

\subsection{Cross-Backbone and Cross-Dataset Breadth}
The memory principle is not tied to one encoder or insertion boundary. Beyond the controlled decoder gains, PCMF raises frozen BLIP-2~\cite{li2023blip2} COCO validation CIDEr from 128.75 to 135.71 (Table~\ref{tab:controlled_breadth}). With shared frozen SigLIP~2 features~\cite{tschannen2025siglip2}, it improves all eight COCO metrics and transfers zero-shot to Flickr8K and NoCaps, gaining +24.07, +10.73, and +20.44 CIDEr, respectively (Table~\ref{tab:siglip_transfer}). Across these studies, PCMF instantiates the same persistence principle at three distinct boundaries---controlled decoder replacement, frozen-prefix refinement, and shared-feature transfer---without requiring a new visual backbone.

\begin{table}[H]
    \caption{Controlled results across four visual interfaces, plus compatibility with frozen BLIP-2.}
    \label{tab:controlled_breadth}
    \centering
    \scriptsize
    \renewcommand{\arraystretch}{0.98}
    \textbf{(a) Controlled decoding across visual interfaces}
    \vspace{0.25em}

    \setlength{\tabcolsep}{1.35pt}
    \begin{tabularx}{\textwidth}{>{\raggedright\arraybackslash}p{0.18\textwidth}>{\raggedright\arraybackslash}p{0.08\textwidth}*{8}{Y}}
        \toprule
        Visual interface & Dec. & B-1 & B-2 & B-3 & B-4 & M & R-L & C & S\\
        \midrule
        ViT-B/16 tuned & Causal & 61.92 & 45.65 & 33.39 & 24.91 & 23.11 & 44.44 & 71.82 & 18.17\\
        \rowcolor{TableGray} & PCMF & \textbf{67.39} & \textbf{50.87} & \textbf{37.38} & \textbf{28.56} & \textbf{25.89} & \textbf{47.33} & \textbf{82.87} & \textbf{20.74}\\
        \shadedmidrule
        CLIP-B/16 frozen & Causal & 64.32 & 48.02 & 35.90 & 26.32 & 24.81 & 45.37 & 75.98 & 18.78\\
        \rowcolor{TableGray} & PCMF & \textbf{69.35} & \textbf{52.99} & \textbf{39.14} & \textbf{30.83} & \textbf{26.99} & \textbf{48.67} & \textbf{85.63} & \textbf{21.64}\\
        \shadedmidrule
        BLIP ViT tuned & Causal & \textbf{74.58} & \textbf{58.77} & \textbf{45.23} & 34.68 & 30.69 & 47.77 & 84.46 & 23.54\\
        \rowcolor{TableGray} & PCMF & 74.41 & 57.61 & 44.21 & \textbf{34.79} & \textbf{30.90} & \textbf{53.84} & \textbf{93.59} & \textbf{23.95}\\
        \shadedmidrule
        ViT-B/16 frozen & Causal & 60.35 & 44.00 & 32.01 & 23.65 & 22.03 & 43.34 & 67.49 & 17.13\\
        \rowcolor{TableGray} & PCMF & \textbf{64.23} & \textbf{48.50} & \textbf{36.18} & \textbf{27.25} & \textbf{23.81} & \textbf{45.97} & \textbf{77.16} & \textbf{19.72}\\
        \shadedbottomrule
    \end{tabularx}

    \vspace{0.45em}
    \begin{minipage}{0.43\textwidth}
        \centering
        \textbf{(b) Frozen BLIP-2 compatibility}
        \vspace{0.25em}

        \setlength{\tabcolsep}{1.8pt}
        \begin{tabularx}{\linewidth}{>{\raggedright\arraybackslash}p{0.52\linewidth}Y}
            \toprule
            Visual interface & CIDEr ($\Delta$)\\
            \midrule
            Vanilla BLIP-2 & 128.75\\
            \rowcolor{TableGray}+ PCMF (Ours) & \scoregain{135.71}{6.96}\\
            \shadedbottomrule
        \end{tabularx}
    \end{minipage}
\end{table}

The two halves of Table~\ref{tab:controlled_breadth} test complementary forms of breadth: controlled decoder replacement across visual interfaces and compatibility with a frozen pretrained host. Positive gains in both settings separate the memory mechanism from any single encoder design.

Transfer is not concentrated in easy images or one favorable domain. Gains remain positive in every COCO object-complexity group and every official NoCaps domain (Table~\ref{tab:transfer_strata_full}).

\begin{table}[ht]
    \caption{COCO object-complexity groups and official NoCaps domains. Positive gains in every slice show that transfer is not driven by a single favorable subset.}
    \label{tab:transfer_strata_full}
    \centering
    \footnotesize
    \renewcommand{\arraystretch}{1.00}
    \begin{minipage}[t]{0.49\textwidth}
        \centering
        \textbf{(a) COCO object complexity}
        \vspace{0.25em}

        \setlength{\tabcolsep}{2.6pt}
        \begin{tabularx}{\linewidth}{>{\raggedright\arraybackslash}p{0.32\linewidth}>{\centering\arraybackslash}p{0.18\linewidth}Y}
            \toprule
            \# Categories & Base & PCMF ($\Delta$)\\
            \midrule
            0--1 & 83.97 & \scoregain{107.72}{23.75}\\
            2--3 & 88.57 & \scoregain{112.14}{23.57}\\
            $\geq$4 & 78.88 & \scoregain{104.15}{25.27}\\
            \bottomrule
        \end{tabularx}
    \end{minipage}
    \hfill
    \begin{minipage}[t]{0.48\textwidth}
        \centering
        \textbf{(b) NoCaps domains}
        \vspace{0.25em}

        \setlength{\tabcolsep}{2.6pt}
        \begin{tabularx}{\linewidth}{>{\raggedright\arraybackslash}p{0.34\linewidth}>{\centering\arraybackslash}p{0.16\linewidth}Y}
            \toprule
            Domain & Base & PCMF ($\Delta$)\\
            \midrule
            In-domain & 54.15 & \scoregain{79.32}{25.17}\\
            Near-domain & 49.11 & \scoregain{69.40}{20.30}\\
            Out-domain & 28.14 & \scoregain{47.00}{18.86}\\
            \bottomrule
        \end{tabularx}
    \end{minipage}
\end{table}

The shared-feature study extends this pattern from interface breadth to dataset transfer. With one frozen SigLIP~2 representation, PCMF improves every reported COCO metric and retains positive zero-shot transfer on Flickr8K and NoCaps (Table~\ref{tab:siglip_transfer}). Both arms use the same frozen visual stream and equal-size bridges, so the large margins should be read as decoder-family transfer rather than a lightweight adapter delta.

\begin{table}[H]
    \caption{Decoder-family transfer with the same frozen SigLIP~2 visual stream and equal-size bridges. The large margins compare complete decoder families; Flickr8K and NoCaps are evaluated zero-shot.}
    \label{tab:siglip_transfer}
    \centering
    \scriptsize
    \renewcommand{\arraystretch}{1.00}
    \setlength{\tabcolsep}{2.0pt}
    \begin{tabularx}{\textwidth}{>{\raggedright\arraybackslash}p{0.14\textwidth}>{\raggedright\arraybackslash}p{0.09\textwidth}*{8}{Y}}
        \toprule
        Dataset & Decoder & B-1 & B-2 & B-3 & B-4 & M & R-L & C & S\\
        \midrule
        COCO & Causal & 58.50 & 46.92 & 35.46 & 25.68 & 22.62 & 50.07 & 84.93 & 17.08\\
        \rowcolor{TableGray} & PCMF & \textbf{75.53} & \textbf{59.71} & \textbf{45.27} & \textbf{33.44} & \textbf{26.68} & \textbf{55.66} & \textbf{109.00} & \textbf{20.86}\\
        \shadedmidrule
        Flickr8K (ZS) & Causal & 62.08 & 47.19 & 32.91 & 21.59 & 20.36 & 48.44 & 53.80 & 14.92\\
        \rowcolor{TableGray} & PCMF & \textbf{70.20} & \textbf{51.51} & \textbf{35.59} & \textbf{23.36} & \textbf{23.09} & \textbf{51.28} & \textbf{64.53} & \textbf{17.33}\\
        \shadedmidrule
        NoCaps (ZS) & Causal & 52.78 & 42.77 & 32.48 & 23.22 & 18.77 & 45.02 & 43.93 & 7.79\\
        \rowcolor{TableGray} & PCMF & \textbf{76.47} & \textbf{60.57} & \textbf{45.28} & \textbf{32.35} & \textbf{23.49} & \textbf{52.76} & \textbf{64.36} & \textbf{10.29}\\
        \shadedbottomrule
    \end{tabularx}
\end{table}

\subsection{Qualitative Analysis}
\begin{figure}[H]
    \centering
    \includegraphics[width=\textwidth,trim=5bp 15bp 5bp 4bp,clip]{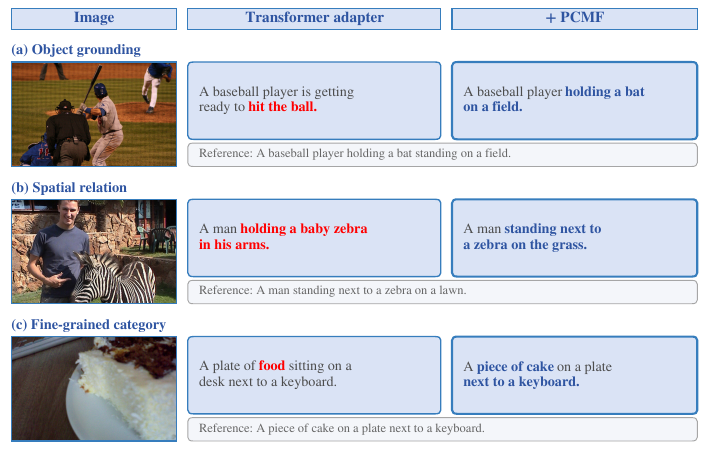}
    \caption{Frozen Qwen2.5-VL-3B examples. PCMF better captures objects, spatial relations, and fine-grained categories; colored phrases mark the decisive difference.}
    \label{fig:qwen_qualitative}
\end{figure}

The qualitative examples make the aggregate gains concrete (Figure~\ref{fig:qwen_qualitative}). Relative to the Transformer visual adapter, PCMF restores the visible bat, corrects the zebra relation from ``holding'' to ``standing next to,'' and replaces the generic ``food'' with ``piece of cake.'' These cases reflect improvements in object presence, spatial relations, and fine-grained categories. Crucially, the comparison is not against incoherent text: the baseline captions are fluent and broadly plausible, while PCMF preserves the decisive object or relation that turns plausibility into visual grounding.

\FloatBarrier
\section{Conclusions}
\label{sec:conclusion}

Autoregressive generation does not benefit from visual context merely because that context is present. PCMF turns a transient visual-token stream into persistent evidence by coupling reusable priors with input-specific, surprise-adaptive memory and returning the retrieved state to generation. Controlled decoders, frozen VLMs, visual-token scaling, interventions, and cross-dataset transfer all point to the same effect: relevant image evidence remains more usable as generation and context grow. Viewed together, the evidence recasts memory from an auxiliary store into an organizing interface that converts dense visual streams into reusable, image-conditioned context for later tokens. Its consistency across replacement and residual interfaces makes persistence a practical design principle rather than a backbone-specific intervention. This offers a direct route from increasingly capable visual encoders to grounded autoregressive generation.

\section*{Acknowledgments}
This work is supported by the Start-up Research Fund for Recruited Talents of Sun Yat-sen University under Grant No. 67000-12266036, and in part by the Major Key Project of Pengcheng Laboratory under Grant No. PCL2025A17-2.

\section*{Disclosure of Interests}
{ The authors have no competing interests to declare.}

\clearpage
\bibliographystyle{splncs04}
\bibliography{main}

\end{document}